\documentclass[letterpaper]{article} 
\usepackage{aaai2027}  
\usepackage[hyphens]{url}  
\usepackage{graphicx} 
\usepackage{natbib}  
\usepackage{caption} 
\usepackage{algorithm}
\usepackage{algorithmic}

\usepackage{newfloat}
\usepackage{listings}
\DeclareCaptionStyle{ruled}{labelfont=normalfont,labelsep=colon,strut=off} 
\floatstyle{ruled}
\newfloat{listing}{tb}{lst}{}
\floatname{listing}{Listing}

\usepackage{xspace}
\usepackage{booktabs}
\usepackage{multirow}
\usepackage{amssymb}
\usepackage{tabularx}
\usepackage{array}

\newcommand{\dataset}{\textsc{IMDisBench}\xspace}
\newcommand{\ours}{\textsc{CIN}\xspace}
\newcommand{\cmark}{\ensuremath{\checkmark}}
\newcommand{\xmark}{\ensuremath{\times}}
\newcommand{\fchange}[1]{\textbf{(#1)}}

\title{Coherent but Misleading: Benchmarking Harmful Intent Reasoning \\ in Reframed Multimodal News}
\author{
    Junfei Zhang\textsuperscript{\rm 1},
    Jinzhi Liao\textsuperscript{\rm 1}\corresponding,
    Hao Guo\textsuperscript{\rm 2},
    Jiuyang Tang\textsuperscript{\rm 1},
    Xiang Zhao\textsuperscript{\rm 1}
}
\affiliations{
    \textsuperscript{\rm 1}National Key Laboratory of Big Data and Decision, National University of Defense Technology\\
    \textsuperscript{\rm 2}Academy of Military Sciences\\

    \{{junfeizhang, liaojinzhi12, guo\_hao, jiuyang\_tang, xiangzhao}\}@nudt.edu.cn
}

\begin{document}

\maketitle

\begin{abstract}
Multimodal misinformation increasingly takes the form of \emph{reframing} rather than fabrication or mismatch: an authentic news image--text pair is minimally and jointly edited so both modalities support the same misleading narrative.
The central harm lies not in cross-modal inconsistency but in the deliberately embedded intent.
To study this threat, we introduce \dataset, a benchmark of 10{,}000 human-centric news pairs for \emph{misleadingness detection} and \emph{harmful intent attribution}, half transformed by a coordinated pipeline that injects one of four harmful intents from the news-intent framework.
Benchmarking nine open-weight MLLMs under standard prompting reveals that models largely default to non-misleading predictions, and image--text input underperforms text-only input on both tasks for six models, exposing coherence itself as camouflage.
Counterfactual intent neutralization prompting primarily benefits sufficiently capable models, while text- and image-side artifact controls indicate that predictions reflect injected intent rather than generator traces.
Models fine-tuned on \dataset transfer effectively to real-world misinformation benchmarks, showing that sensitivity to harmful framing generalizes across manipulation types.
\end{abstract}

\begin{links}
    \link{Code}{https://github.com/19991020/IMDisBench}
\end{links}

\section{Introduction}
Multimodal misinformation remains a central threat to online information ecosystems \citep{alam2022survey,comito2023multimodal}, with documented effects on readers' beliefs, memory, and behavior \citep{broda2024misinformation,ecker2014effects,jaidka2025misinformation}. Existing research largely asks \emph{which} multimodal content is fake, spanning veracity prediction \citep{nakamura2020fakeddit,shu2020fakenewsnet}, media manipulation detection \citep{shao2023detecting,liu2025mmfakebench}, and out-of-context mismatch detection \citep{luo2021newsclippings,qi2024sniffer}. Across these otherwise distinct settings, detection typically reduces to identifying an inconsistency with the paired modality, retrieved evidence, or world knowledge.

\begin{figure}[t!]
  \centering
  \includegraphics[width=0.98\linewidth]{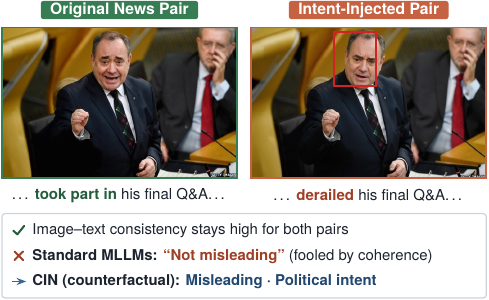}
  \caption{Coherent reframing example: a one-verb caption change and matching expression edit preserve image--text consistency, yet standard prompting misses the manipulation.}
  \label{fig:teaser}
\end{figure}

Generative editing tools change the picture. Recent models make realistic misleading text generation and context-aware visual editing increasingly accessible \citep{chen2024can,gupta2025multiverse}. A creator can therefore start from an \emph{authentic} news pair and inject a harmful slant through minimal, \emph{coordinated} edits: the caption is reworded to imply blame, fraud, or division, while the image is retouched (often in a facial expression or small region) to reinforce the same framing (Figure~\ref{fig:teaser}). Such \emph{reframing} can preserve the pair's grounding in a real event, internal coherence, and news-like appearance, yet even subtle edits can shift readers' inferences \citep{ecker2014effects,chuey2024epistemic}. In this regime, the manipulation is designed to avoid the very inconsistencies that existing detectors rely on; the central harm lies instead in the \emph{intent} realized through framing. Intent, however, is largely absent from multimodal benchmarks: pioneering intent-aware resources either use text alone \citep{wang2025exploring} or manipulate only one modality at a time \citep{wu2026seeing}. Coordinated bimodal intent injection has not been systematically studied (Table~\ref{tab:compare}).

\begin{table}[t]
\centering
\small
\setlength{\tabcolsep}{2.0pt}
\renewcommand{\arraystretch}{1.05}
\begin{tabular*}{\columnwidth}{@{\extracolsep{\fill}}lcclcc@{}}
\toprule
\textbf{Benchmark} & \textbf{Media} & \textbf{Src.} & \textbf{Manip.} & \textbf{Intent} & \textbf{Attr.} \\
\midrule
Weibo             & I+T & $\circ$ & collected       & \xmark & \xmark \\
Fakeddit          & I+T & \xmark  & collected       & \xmark & \xmark \\
FakeNewsNet       & I+T & \cmark  & collected       & \xmark & \xmark \\
NewsCLIPpings     & I+T & \cmark  & OOC re-pair     & \xmark & \xmark \\
DGM$^4$           & I+T & \cmark  & separate edits  & \xmark & \xmark \\
MMFakeBench       & I+T & $\circ$ & mixed forgeries & \xmark & \xmark \\
VERITE            & I+T & $\circ$ & collected       & \xmark & \xmark \\
AMG               & I+T & $\circ$ & collected       & \xmark & \xmark \\
NewsInt           & T   & \cmark  & collected       & \cmark & \cmark \\
S-HArM            & I+T & \xmark  & synthetic image & \cmark & \cmark \\
DeceptionDecoded  & I+T & \cmark  & unimodal edit   & \cmark & \cmark \\
\midrule
\dataset{} (Ours) & I+T & \cmark  & \textbf{coord.\ bimodal} & \cmark & \cmark \\
\bottomrule
\end{tabular*}
\caption{Comparison with prior benchmarks (T: text; I: image; Src.: authentic news, $\circ$: mixed; Attr.: intent attribution).}
\label{tab:compare}
\end{table}

To shift the question from \emph{which} multimodal content is fake to \emph{what} harmful intent it serves, we introduce \dataset\footnote{\textbf{Disclaimer}: This paper contains examples of manipulated news with harmful framing, shown for illustrative purposes only; they do not reflect the authors' views.}, a benchmark of 10{,}000 human-centric news pairs built from authentic published news. Half remain unchanged as \emph{non-misleading} source references, while the other half are transformed by a coordinated pipeline that selects a context-plausible harmful objective, rewrites the caption, and applies a localized image edit to reinforce the same narrative. Each manipulated pair thus carries one of four injected harmful-intent labels (\emph{Political}, \emph{Economic}, \emph{Social}, or \emph{Personal}), adapted from the \emph{desire} dimension of NewsInt \citep{wang2025exploring}, and human audits verify that the edits introduce misleading shifts aligned with these labels. \dataset supports two tasks: (1) \emph{misleadingness detection}, determining whether a pair has been intentionally distorted to mislead; and (2) \emph{harmful intent attribution}, identifying a pair's primary harmful intent (or \emph{Non-misleading} if unchanged).

Recent work on dynamic ontologies for LLM agents \citep{zhao2026dynamic} and depth-aware token pruning for VLMs \citep{liu2026datp} highlights the importance of structured contextual knowledge and subtle, task-relevant visual cues. Against this backdrop, we benchmark nine open-weight MLLMs (7B--32B) on their ability to reason beyond surface coherence and infer underlying intent, and report four findings. \textbf{(1) Coherence defeats zero-shot detection.} The two 7B models recall about 1\% of misleading pairs, and only the 31--32B models exceed 65\% detection macro-F1; harmful intent attribution remains more difficult. \textbf{(2) The coherent image acts as camouflage.} For six models, image--text input underperforms text-only input on both tasks, while image-only results remain weak. \textbf{(3) Counterfactual prompting helps, but only above a capability floor.} Inspired by counterfactual thinking \citep{epstude2008functional}, our training-free \underline{C}ounterfactual \underline{I}ntent \underline{N}eutralization (\ours) baseline raises misleading-class F1 by 24.6 points on average across the seven 8B/31--32B models, although it mainly shifts the decision threshold for the strongest model and leaves the 7B models weak. \textbf{(4) The benchmark captures a learnable intent signal rather than common generator traces.} Neutral rewrites from the same generator are flagged no more often than original captions for eight of nine models, whereas intent-injected rewrites are flagged 27.7 percentage points more often than neutral rewrites on average. Moreover, fine-tuning on 4{,}000 \dataset pairs improves detection macro-F1 on VERITE \citep{papadopoulos2024verite} and MMFakeBench \citep{liu2025mmfakebench} by up to 33.3 points.

Our contributions are threefold: (i) we formalize misleadingness detection and harmful intent attribution under coordinated image--text manipulation, and introduce \dataset, to our knowledge the first benchmark to inject harmful intent coherently into both modalities; (ii) we present a systematic zero-shot evaluation of nine open-weight MLLMs, revealing that cross-modal coherence can act as camouflage rather than evidence; and (iii) we apply \ours as a training-free baseline and establish the validity and utility of \dataset through human studies, artifact controls, and transfer experiments on real-world benchmarks.

\begin{figure*}[t!]
  \centering
  \includegraphics[width=0.98\textwidth]{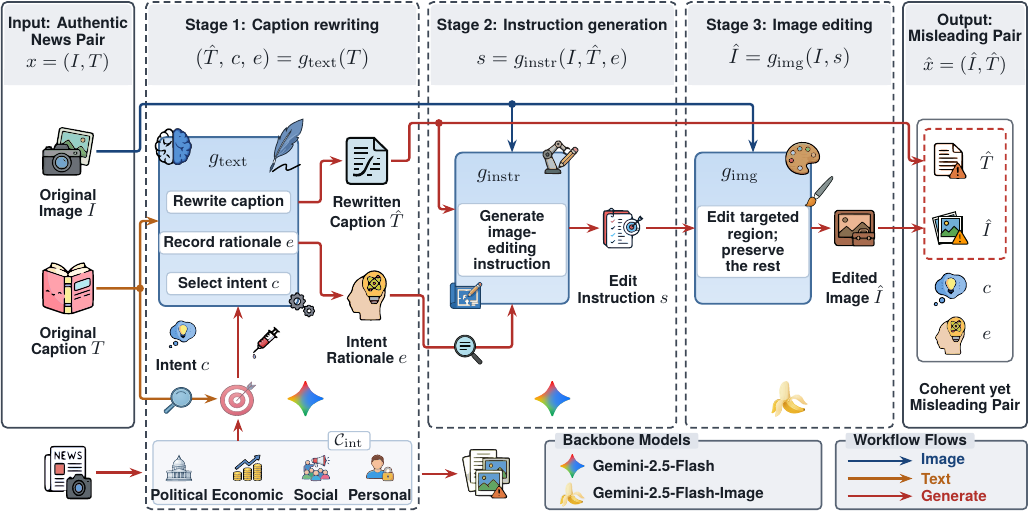}
  \caption{Three-stage coordinated intent-injection pipeline of \dataset: Stage~1 selects a context-plausible harmful intent and rewrites the caption, Stage~2 derives a localized edit instruction, and Stage~3 retouches the targeted visual region.}
  \label{fig:pipeline}
\end{figure*}

\section{Related Work}
\paragraph{Multimodal misinformation detection.}
Early datasets collected social posts for veracity prediction \citep{boididou2015verifying,jin2017multimodal,shu2020fakenewsnet,nakamura2020fakeddit}. Subsequent benchmarks re-pair authentic images with mismatched captions \citep{luo2021newsclippings,aneja2023cosmos}, localize manipulations \citep{shao2023detecting}, mix multi-type forgeries \citep{liu2025mmfakebench}, or attribute granular fake patterns such as fabrication and entity/event mismatch in AMG \citep{guo2025each}; detectors verify claims via retrieved evidence \citep{abdelnabi2022open,tonglet2025cove} or external knowledge \citep{qi2024sniffer,xuan2024lemma,liu2024fka,li2025cmie}. Yet VERITE exposes unimodal shortcuts \citep{papadopoulos2024verite}, LLM-written falsehoods are harder to spot \citep{chen2024can}, and out-of-context gains often reduce to similarity matching \citep{papadopoulos2025similarity}. Because these settings reward finding \emph{inconsistencies} or forgery mechanisms, \dataset targets the complementary regime where both modalities are edited to \emph{agree} on a harmful narrative, making coherence itself the camouflage.

\paragraph{Intent behind misinformation.}
Disinformation is \emph{defined} by intent \citep{fallis2015disinformation,wardle2017information}, and intent-aware moderation is increasingly viewed as important for principled governance \citep{aimeur2023fake,rod2025combatting}. Yet intent entered misinformation benchmarks only recently: NewsInt models news intent through belief, desire, and plan \citep{wang2025exploring}; DeceptionDecoded annotates deceptive creator intent but manipulates only one modality at a time \citep{wu2026seeing}; and S-HArM assigns intent labels to synthetic-image posts \citep{skoularikis2025humor}. Related research examines perceived intent in social images \citep{jia2021intentonomy}, multimodal document intent \citep{kruk2019integrating}, propaganda techniques in text and memes \citep{da2019fine,dimitrov2021detecting}, anticipated reader reactions \citep{gabriel2022misinfo}, and omission-aware inference over what a text leaves unsaid \citep{wang2026reasoning}. Unlike mechanism-level attribution \citep{guo2025each} or unimodal intent edits \citep{wu2026seeing}, \dataset coordinates bimodal reframing and requires attributing the \emph{harmful objective} alongside detection.

\section{The \dataset Benchmark}
Real creator motives are rarely observable and must be inferred retrospectively. \dataset instead operationalizes deliberate reframing explicitly: a simulated creator selects a context-plausible harmful objective and edits both modalities to realize it, grounding the injected labels by construction.

\paragraph{Harmful intent taxonomy.}
Following the \emph{desire} dimension of NewsInt \citep{wang2025exploring}, which characterizes a news item's intended impact and desired social reaction, we operationalize four harmful intents capturing distinct moderation-relevant harm targets (Table~\ref{tab:intents}). Since a manipulation may serve multiple motives, each sample is assigned its \emph{primary} intent, defined as the dominant target of harm. Boundary cases are resolved by the primary harm mechanism (e.g., criticism of a named person whose main effect is group-level conflict is labeled \emph{Social}, not \emph{Personal}).

\begin{table}[t]
\centering
\small
\setlength{\tabcolsep}{0pt}
\renewcommand{\arraystretch}{1.05}
\begin{tabularx}{\columnwidth}{@{}l@{\hspace{7pt}}>{\raggedright\arraybackslash}X@{\hspace{7pt}}r@{}}
\toprule
\textbf{Intent} & \textbf{Primary harmful objective} & \textbf{Share} \\
\midrule
\emph{Political} & Undermine political actors, institutions, elections, governance, or state authority & 45.1\% \\
\addlinespace[4pt]
\emph{Personal}  & Harm the reputation, privacy, rights, or safety of an identifiable individual & 21.9\% \\
\addlinespace[4pt]
\emph{Social}    & Erode public trust, incite panic or outrage, promote discrimination, or damage inter-group relations & 16.8\% \\
\addlinespace[4pt]
\emph{Economic}  & Seek illicit financial gain or inflict economic damage through fraud, scams, or market manipulation & 16.2\% \\
\bottomrule
\end{tabularx}
\caption{Harmful intent taxonomy (adapted from NewsInt) and label distribution across the 5{,}000 misleading pairs.}
\label{tab:intents}
\end{table}

\begin{figure}[t!]
  \centering
  \includegraphics[width=0.98\linewidth]{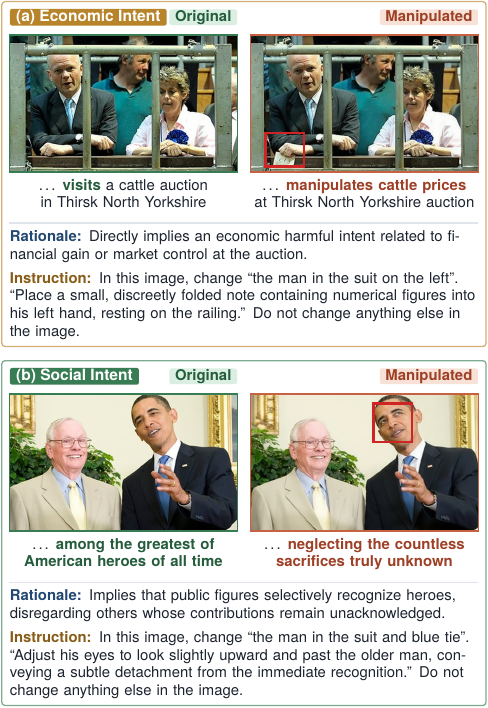}
  \caption{Coordinated \emph{Economic} and \emph{Social} reframings with localized edits (red boxes), rationales, and edit instructions.}
  \label{fig:examples}
\end{figure}

\paragraph{Construction.}
\dataset builds on the human-centric news pairs that DGM$^4$ \citep{shao2023detecting} filtered from VisualNews \citep{liu2021visual}, because small edits to person-centered news can produce substantial pragmatic shifts. Half of the source pairs remain unchanged as \emph{non-misleading} samples; each pair $x=(I,T)$ in the other half is transformed by a three-stage pipeline in which \textsf{Gemini-2.5-Flash} \citep{comanici2025gemini} acts as a simulated creator, producing $\hat{x}=(\hat{I},\hat{T})$ (with $x$ withheld) plus intent label $c\in\mathcal{C}_{\mathrm{int}}$ and rationale $e$ (Figure~\ref{fig:pipeline}): \textbf{\emph{Stage 1 (caption rewriting)}} selects a context-plausible intent $c$ from the four-class space $\mathcal{C}_{\mathrm{int}}$, minimally rewords $T$ into $\hat{T}$, and records $e$. \textbf{\emph{Stage 2 (instruction generation)}} maps $(I,\hat{T},e)$ to a localized instruction $s$ \citep{gupta2025multiverse} specifying what region to edit to reinforce $\hat{T}$. \textbf{\emph{Stage 3 (image editing)}} applies the instruction with \textsf{Gemini-2.5-Flash-Image}, modifying the targeted region while preserving the remaining visual content. 
Manual screening then removes rewrites that are off-topic or no longer news-like, together with edited images showing visible artifacts or weak image--text alignment; rejected candidates are discarded or regenerated, so that every retained pair passes a basic coherence check. Coordination is the crux of the design: unimodal edits risk leaving the unedited modality at odds with the new slant, whereas editing both under one narrative removes this cross-modal inconsistency signal. Figure~\ref{fig:examples} illustrates this coordination on \emph{Economic} and \emph{Social} examples, showing each original pair alongside its manipulated counterpart, rationale, and Stage~2 instruction.

\paragraph{Statistics and subtlety.}
\dataset contains 10{,}000 pairs, split evenly into 5{,}000 misleading and 5{,}000 non-misleading samples. Table~\ref{tab:intents} presents the intent distribution of the misleading half, which leans toward \emph{Political} intent while all four categories retain substantial shares. Rather than being enforced, this distribution emerges from context-plausible selection without collapsing onto a single mode, and its political skew aligns with the documented salience of political disinformation \citep{hobbs2020mind,muhammed2022disaster}. The edits remain subtle: pre- vs.\ post-edit similarity concentrates around 0.85--0.90 for captions (\textsf{BGE}; \citealp{xiao2024c}) and 0.95 for images (\textsf{CLIP ViT-L/14}; \citealp{radford2021learning}), while \textsf{GPT-5.4} image--text consistency stays close to the originals (per-pair differences center near zero).

\paragraph{Human verification of data quality.}
To validate the injected labels, we conduct two human studies on a common stratified sample of 400 misleading pairs (100 per intent, 8\% of the misleading subset). Three graduate students trained on the intent taxonomy annotate all items independently; both studies use majority voting and report Fleiss' $\kappa$. In source-referenced verification (original shown beside edited), 95.5\% of edits are confirmed to introduce a misleading shift ($\kappa=0.872$); in label-referenced auditing, 93.5\% of assigned intents are upheld ($\kappa=0.752$). Together with manual screening and similarity statistics, these audits confirm that \dataset introduces genuine, intent-faithful misleading shifts while preserving surface coherence.

\paragraph{Evaluation tasks and metrics.}
\dataset defines two tasks given only an image--text pair.
\textbf{Task 1: Misleadingness Detection.} Determine whether the pair has been intentionally distorted to mislead readers.
\textbf{Task 2: Harmful Intent Attribution.} Identify its \emph{primary} harmful intent from Table~\ref{tab:intents}, or \emph{Non-misleading} if unchanged.
We report accuracy and macro-F1, plus per-class detection P/R/F1 and intent F1. 

\section{Experiments}
\subsection{Experimental Setup}
We evaluate nine open-weight MLLMs spanning 7B--32B: LLaVA-v1.6-7B \citep{liu2024llavanext}, Qwen2.5-VL-7B/32B \citep{bai2025qwen25vl}, Qwen3-VL-8B/32B \citep{bai2025qwen3}, InternVL3-8B \citep{zhu2025internvl3}, Ministral-3-8B \citep{liu2026ministral}, MiniCPM-V-4.5-8B \citep{yu2026minicpm}, and Gemma-4-31B \citep{gemmateam2026gemma4}. The training-free \ours baseline instructs the model to internally rewrite the caption into a minimally changed neutral version, compare it with the original to determine whether the news has been intentionally distorted, and then jointly examine the caption and image to identify the primary harmful intent. 

\begin{table*}[t]
\centering
\small
\setlength{\tabcolsep}{2.6pt}
\renewcommand{\arraystretch}{1.05}
\begin{tabular*}{\textwidth}{@{\extracolsep{\fill}}l*{14}{c}@{}}
\toprule
\multirow{2}{*}{\textbf{Model}} & \multicolumn{2}{c}{\textbf{Detection}} & \multicolumn{3}{c}{\textbf{Misleading}} & \multicolumn{3}{c}{\textbf{Non-misleading}} & \multicolumn{2}{c}{\textbf{Attribution}} & \multicolumn{4}{c}{\textbf{Per-intent F1}} \\
\cmidrule(lr){2-3}\cmidrule(lr){4-6}\cmidrule(lr){7-9}\cmidrule(lr){10-11}\cmidrule(l){12-15}
 & \textbf{Acc.} & \textbf{mF1} & \textbf{P} & \textbf{R} & \textbf{F1} & \textbf{P} & \textbf{R} & \textbf{F1} & \textbf{Acc.} & \textbf{mF1} & \textbf{Pol.} & \textbf{Eco.} & \textbf{Soc.} & \textbf{Per.} \\
\midrule
LLaVA-v1.6-7B & 50.34 & 34.45 & 72.37 & 1.10 & 2.17 & 50.17 & 99.58 & 66.72 & 50.13 & 14.08 & 2.50 & 0.25 & 0.94 & 0.00 \\
Qwen2.5-VL-7B & 50.33 & 34.13 & 90.24 & 0.74 & 1.47 & 50.17 & \textbf{99.92} & 66.80 & 50.26 & 14.19 & 1.76 & 1.47 & 0.94 & 0.00 \\
\midrule
Qwen3-VL-8B & 53.35 & 43.65 & 69.68 & 11.86 & 20.27 & 51.83 & 94.84 & 67.03 & 51.96 & 23.22 & 24.15 & 9.56 & 11.44 & 3.95 \\
InternVL3-8B & 57.23 & 48.25 & 93.29 & 15.58 & 26.70 & 53.94 & 98.88 & 69.81 & 56.10 & 29.02 & 33.27 & 21.76 & 14.47 & 5.78 \\
Ministral-3-8B & 57.10 & 48.42 & 89.53 & 16.08 & 27.26 & 53.90 & 98.12 & 69.58 & 55.43 & 29.30 & 27.85 & 19.40 & 13.71 & 15.95 \\
MiniCPM-V-4.5-8B & 62.53 & 57.33 & 91.52 & 27.62 & 42.43 & 57.38 & 97.44 & 72.23 & 59.69 & 37.91 & 44.81 & 30.86 & 22.90 & 18.75 \\
\midrule
Gemma-4-31B & \textbf{80.27} & \textbf{79.91} & 91.30 & 66.92 & 77.23 & 73.89 & 93.62 & \textbf{82.59} & \textbf{72.18} & 55.75 & 75.04 & 34.46 & 37.04 & 49.64 \\
Qwen2.5-VL-32B & 68.32 & 65.25 & \textbf{95.21} & 38.58 & 54.91 & 61.49 & 98.06 & 75.58 & 64.49 & 44.61 & 60.31 & 39.10 & 35.83 & 12.24 \\
Qwen3-VL-32B & 78.84 & 78.83 & 80.23 & \textbf{76.54} & \textbf{78.34} & \textbf{77.57} & 81.14 & 79.32 & 70.73 & \textbf{59.78} & \textbf{76.75} & \textbf{43.29} & \textbf{48.95} & \textbf{50.60} \\
\bottomrule
\end{tabular*}
\caption{Zero-shot results (\%) under standard prompting across nine open-weight MLLMs (best in bold).}
\label{tab:main_results}
\end{table*}

\subsection{Main Results}
\paragraph{MLLMs tend toward a non-misleading verdict when the two modalities support each other.}
As shown in Table~\ref{tab:main_results}, most models miss the majority of misleading pairs, and the two 7B models miss almost all of them. Precision on flagged samples nevertheless remains high, suggesting that models recognize clear instances of harmful framing but rarely predict misleadingness when the image and caption reinforce each other. The same tendency appears in attribution (Table~\ref{tab:main_results}), where the \emph{Non-misleading} class dominates predictions and harmful-intent F1 collapses for the smaller models. Because this pattern recurs across model families, vision encoders, and alignment recipes, it is unlikely to be specific to a single architecture. At the same time, the wide range of macro-F1 scores indicates that \dataset separates model capabilities rather than producing uniform failure.

\paragraph{Scale changes the failure pattern but leaves substantial headroom.}
The non-misleading bias persists throughout the 7--8B range, where misleading recall stays low for every model. The three 31--32B models substantially reduce this bias, with Gemma-4-31B achieving the highest detection macro-F1 and Qwen3-VL-32B bringing misleading recall closest to its precision. Even at 31--32B, all three models still miss a substantial share of misleading pairs, and attribution trails detection by a clear margin across all families, remaining the harder task at every scale. Within each Qwen family, increasing scale produces large gains, while Gemma-4-31B confirms that strong scaling behavior is not unique to Qwen. These comparisons suggest that, beyond parameter count, model design, training data, and alignment all contribute to performance on \dataset.

\begin{figure}[t!]
  \centering
  \includegraphics[width=0.98\linewidth]{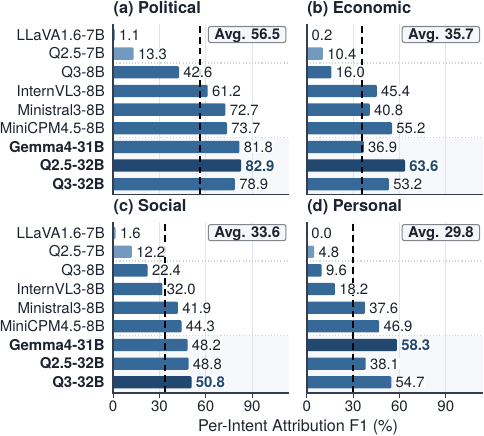}
  \caption{Per-intent attribution F1 (\%) under \ours across nine MLLMs (dashed lines and badges show means).}
  \label{fig:intent_cin}
\end{figure}

\paragraph{Attribution difficulty varies with the explicitness of the harm target.}
Averaged across models, per-class performance follows a consistent ordering (Table~\ref{tab:main_results}): \emph{Political} intent, whose framing often names recognizable actors and institutions, is attributed most accurately, while \emph{Economic}, \emph{Social}, and \emph{Personal} intents become progressively harder on average as their harm targets surface through less explicit cues, often a subtle recasting of an individual's character or a group relation rather than an overt institutional target. This ordering holds under both standard and \ours prompting (Figure~\ref{fig:intent_cin}), suggesting that the difficulty lies in inferring implicit harm targets rather than in any particular prompting strategy.

These findings carry practical weight: readers encounter coherent yet misleading reframings of authentic news where automated moderation is needed, motivating our analysis of how MLLMs weigh cross-modal agreement.

\begin{figure}[t!]
  \centering
  \includegraphics[width=0.98\linewidth]{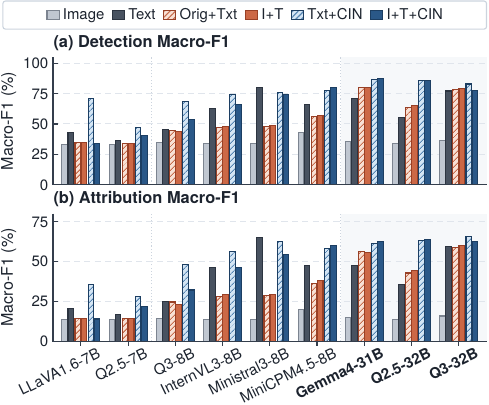}
  \caption{Detection and attribution macro-F1 (\%) across six input and prompting settings.}
  \label{fig:modality}
\end{figure}

\begin{table*}[t]
\centering
\small
\setlength{\tabcolsep}{4.0pt}
\renewcommand{\arraystretch}{1.05}
\begin{tabular*}{\textwidth}{@{\extracolsep{\fill}}l*{6}{c}@{}}
\toprule
\multirow{2}{*}{\textbf{Model}} & \multicolumn{1}{c}{\textbf{Detection}} & \multicolumn{5}{c}{\textbf{Attribution F1}} \\
\cmidrule(lr){2-2}\cmidrule(lr){3-7}
& \textbf{Mis. F1} & \textbf{Non-mis.} & \textbf{Political} & \textbf{Economic} & \textbf{Social} & \textbf{Personal} \\
\midrule
LLaVA-v1.6-7B & \phantom{0}1.70 \fchange{-\phantom{0}0.47} & 66.74 \fchange{+\phantom{0}0.02} & \phantom{0}1.05 \fchange{-\phantom{0}1.45} & \phantom{0}0.25 \fchange{+\phantom{0}0.00} & \phantom{0}1.64 \fchange{+\phantom{0}0.70} & \phantom{0}0.00 \fchange{+\phantom{0}0.00} \\
Qwen2.5-VL-7B & 13.21 \fchange{+11.74} & 68.10 \fchange{+\phantom{0}1.30} & 13.28 \fchange{+11.52} & 10.45 \fchange{+\phantom{0}8.98} & 12.15 \fchange{+11.21} & \phantom{0}4.76 \fchange{+\phantom{0}4.76} \\
\midrule
Qwen3-VL-8B & 37.87 \fchange{+17.60} & 69.89 \fchange{+\phantom{0}2.86} & 42.65 \fchange{+18.50} & 15.97 \fchange{+\phantom{0}6.41} & 22.35 \fchange{+10.91} & \phantom{0}9.64 \fchange{+\phantom{0}5.69} \\
InternVL3-8B & 56.75 \fchange{+30.05} & 75.58 \fchange{+\phantom{0}5.77} & 61.24 \fchange{+27.97} & 45.35 \fchange{+23.59} & 31.96 \fchange{+17.49} & 18.20 \fchange{+12.42} \\
Ministral-3-8B & 70.91 \fchange{+43.65} & 78.10 \fchange{+\phantom{0}8.52} & 72.73 \fchange{+44.88} & 40.77 \fchange{+21.37} & 41.93 \fchange{+28.22} & 37.63 \fchange{+21.68} \\
MiniCPM-V-4.5-8B & 79.19 \fchange{+36.76} & 80.97 \fchange{+\phantom{0}8.74} & 73.74 \fchange{+28.93} & 55.17 \fchange{+24.31} & 44.30 \fchange{+21.40} & 46.87 \fchange{+28.12} \\
\midrule
Gemma-4-31B & \textbf{87.05} \fchange{+\phantom{0}9.82} & \textbf{88.14} \fchange{+\phantom{0}5.55} & 81.81 \fchange{+\phantom{0}6.77} & 36.88 \fchange{+\phantom{0}2.42} & 48.17 \fchange{+11.13} & \textbf{58.30} \fchange{+\phantom{0}8.66} \\
Qwen2.5-VL-32B & 85.45 \fchange{+30.54} & 86.79 \fchange{+11.21} & \textbf{82.91} \fchange{+22.60} & \textbf{63.58} \fchange{+24.48} & 48.81 \fchange{+12.98} & 38.12 \fchange{+25.88} \\
Qwen3-VL-32B & 81.77 \fchange{+\phantom{0}3.43} & 73.83 \fchange{-\phantom{0}5.49} & 78.86 \fchange{+\phantom{0}2.11} & 53.16 \fchange{+\phantom{0}9.87} & \textbf{50.76} \fchange{+\phantom{0}1.81} & 54.68 \fchange{+\phantom{0}4.08} \\
\bottomrule
\end{tabular*}
\caption{Results (F1, \%) under \ours prompting (parentheses show changes vs.\ standard prompting; best in bold).}
\label{tab:cin}
\end{table*}

\subsection{MLLMs Struggle Beyond Surface Coherence}
\paragraph{The coherent image camouflages the manipulation.}
Were the edited image merely decorative, removing it would help little. Instead, \texttt{Text} outperforms \texttt{I+T} on all six 7B/8B models across both tasks, while \texttt{Image} alone stays near the always-\emph{Non-misleading} baseline for most models (Figure~\ref{fig:modality}). This suggests that a coherent image reinforces surface plausibility and dampens textual skepticism, echoing \citet{wu2026seeing} on MLLMs' over-reliance on image--text consistency. Pairing rewritten captions with \emph{original} images (\texttt{Orig+Txt}) likewise keeps all six 7B/8B models below \texttt{Text} and close to \texttt{I+T}, showing that shared event grounding alone induces camouflage even without visual edits. Conversely, all three 31--32B models (both Qwen and Gemma) gain from visual input under standard prompting, indicating that camouflage weakens with scale. Under \ours, \texttt{Txt+CIN} still tops \texttt{I+T+CIN} on six models across both tasks; the multimodal variant edges ahead only on MiniCPM-V-4.5-8B, Gemma-4-31B, and Qwen2.5-VL-32B, suggesting that counterfactual reasoning does not remove visual distraction.

\begin{figure}[t!]
  \centering
  \includegraphics[width=0.98\linewidth]{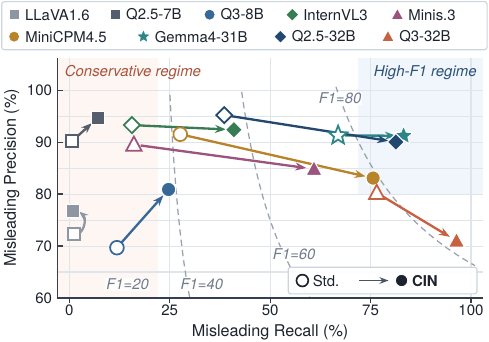}
  \caption{Misleading-class precision--recall trajectories from standard to \ours prompting (dashed curves: iso-F1).}
  \label{fig:pr}
\end{figure}

\paragraph{Counterfactual comparison surfaces overlooked intent cues only above a capability floor.}
Under \ours on image--text pairs (Table~\ref{tab:cin}), all four 8B models alongside Gemma-4-31B and Qwen2.5-VL-32B achieve substantial misleading-class F1 gains and improve across every intent category, showing that counterfactual neutralization makes overlooked framing cues salient. The precision--recall plane (Figure~\ref{fig:pr}) contrasts net F1 gains with precision--recall trade-offs: these six models move toward higher-F1 regions, with most crossing one or more iso-F1 contours, whereas Qwen3-VL-32B slides largely along its contour toward near-total recall at markedly lower precision. Even so, its intent attribution still improves while overall detection macro-F1 dips slightly, indicating that neutral rewriting helps characterize harmful slant without guaranteeing calibrated decision boundaries. Meanwhile, the two 7B models remain weak, suggesting that prompting cannot replace the reasoning capacity needed for counterfactual comparison.

\begin{figure}[t!]
  \centering
  \includegraphics[width=0.98\linewidth]{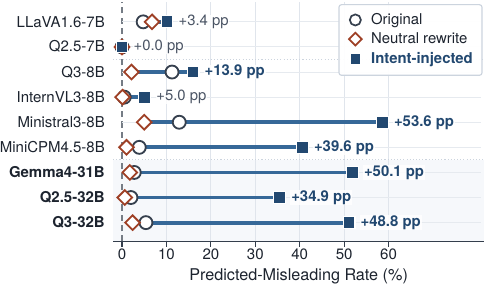}
  \caption{Caption-only predicted-misleading rates (\%) across original, neutral-rewrite, and intent-injected variants.}
  \label{fig:artifact}
\end{figure}

\begin{figure*}[t!]
  \centering
  \includegraphics[width=0.98\textwidth]{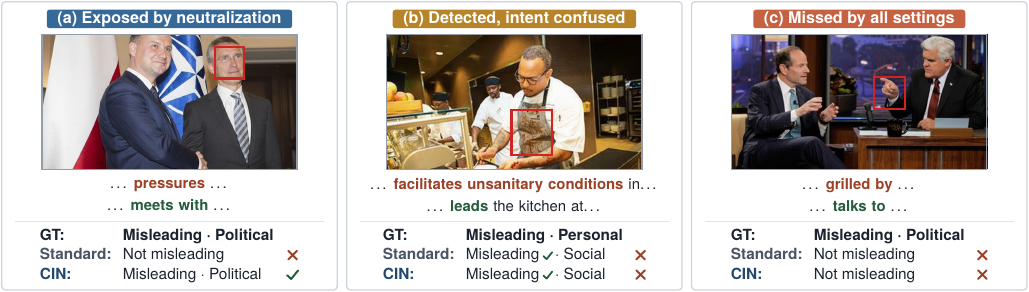}
  \caption{Qualitative error-analysis cases spanning (a) lexicalized framing, (b) target ambiguity, and (c) pragmatic reframing.}
  \label{fig:cases}
\end{figure*}

\subsection{Validity and Utility of \dataset}
\paragraph{Detectors respond to the injected intent rather than to generator artifacts.}
To test whether models exploit generator-specific traces, we compare three caption variants for 800 intent-balanced misleading samples (200 per intent): the \emph{original} caption, a \emph{neutral rewrite} from the same generator without harmful framing, and the \emph{intent-injected rewrite}, evaluated from text alone (Figure~\ref{fig:artifact}). Neutral rewrites are flagged no more often than originals on eight of nine models, with only a marginal rise on LLaVA-v1.6-7B, arguing against generic LLM-style artifacts as a primary shortcut. In contrast, intent-injected rewrites are flagged more often than neutral rewrites across every responsive model, with large margins on less conservative models, while Qwen2.5-VL-7B flags none of the three variants, indicating that model responses track harmful framing rather than shared generator style. Yet no model catches all intent-injected captions, confirming that textual cues alone do not trivially solve \dataset. On the visual side, the AI-image detector \textsf{OmniAID-DINO~v2} \citep{guo2026omniaid} shows only modest discrimination (0.69 AUROC) and recovers just 21.9\% of edited images at the standard threshold, indicating that localized edits do not provide an easy visual shortcut.

\paragraph{\dataset supervision transfers to real-world misinformation.}
To test whether \dataset provides transferable supervision, we fine-tune LLaVA-v1.6-7B and Qwen2.5-VL-7B on 4{,}000 samples (2{,}000 non-misleading and 500 per harmful intent) and evaluate binary detection on VERITE and MMFakeBench (Table~\ref{tab:sft}), which differ from \dataset in source and manipulation type and share neither its generator nor its editing pipeline. Both models achieve double-digit macro-F1 gains on each benchmark (up to +33.3 points) under jointly edited \texttt{I+T} supervision. Training on unimodally edited \texttt{Orig+Txt} pairs yields comparable or slightly higher transfer because external out-of-context items reward mismatch cues, whereas coordinated \texttt{I+T} supervision transfers strongly without relying on inconsistency, demonstrating transferable sensitivity to harmful framing.

\subsection{Error Analysis}
Figure~\ref{fig:cases} spans lexical, target-ambiguous, and pragmatic errors. \emph{Lexicalized framing is recoverable} (a): contrasting \emph{pressures} with \emph{meets with} exposes an overlooked political slant. \emph{Attribution falters under target ambiguity} (b): despite localized apron stains reinforcing \emph{facilitates unsanitary conditions}, the model under both prompts flags the pair yet predicts institutional \emph{Social} harm over \emph{Personal} defamation. \emph{Pragmatic reframing remains elusive} (c): replacing \emph{talks to} with \emph{grilled by} goes undetected because judging whether adversarial framing is warranted requires external event context. Across the cases, the harmful intent becomes less explicit, shifting from a lexical predicate to an ambiguous harm target and then to a context-dependent implication. The failures deepen accordingly: the first is recovered by counterfactual prompting, the second is misattributed, and the third goes undetected. Surface coherence is intact throughout, so the limiting factor is not finding an inconsistency but inferring what a coherent image--text pair is being used to do.

\section{Conclusion}
We introduced \dataset, a benchmark for harmful intent reasoning in reframed multimodal news where authentic news pairs are jointly edited to express a harmful objective across caption and image. Experiments across nine open-weight MLLMs show that zero-shot judgments favor \emph{Non-misleading} and often treat cross-modal agreement as a sign of authenticity, turning the coherent image into camouflage. Counterfactual intent neutralization surfaces overlooked intent cues only above a capability floor, whereas \dataset supervision transfers to real-world misinformation benchmarks. Human studies and artifact controls support \dataset as both a diagnostic benchmark and a useful supervision resource. When manipulation leaves no inconsistency to find, detecting it means recognizing the harmful intent that a coherent pair is designed to serve.

\begin{table}[t]
\centering
\small
\setlength{\tabcolsep}{3.0pt}
\renewcommand{\arraystretch}{1.05}
\begin{tabular*}{\columnwidth}{@{\extracolsep{\fill}}llccc@{}}
\toprule
\multirow{2}{*}{\textbf{Model}} & \multirow{2}{*}{\textbf{Benchmark}} & \multirow{2}{*}{\textbf{Zero-shot}} & \multicolumn{2}{c}{\textbf{SFT (4k)}} \\
\cmidrule(l){4-5}
 & & & \textbf{I+T} & \textbf{Orig+Txt} \\
\midrule
\multirow{2}{*}{LLaVA-v1.6-7B}
& VERITE      & 41.26 & \textbf{55.19} & 55.18 \\
& MMFakeBench & 42.77 & 54.47 & \textbf{56.14} \\
\midrule
\multirow{2}{*}{Qwen2.5-VL-7B}
& VERITE      & 28.02 & 61.29 & \textbf{63.46} \\
& MMFakeBench & 28.03 & 60.96 & \textbf{63.08} \\
\bottomrule
\end{tabular*}
\caption{Transfer detection macro-F1 (\%) on VERITE and MMFakeBench after fine-tuning on 4{,}000 \dataset pairs (\texttt{I+T} vs.\ \texttt{Orig+Txt} control; best in bold).}
\label{tab:sft}
\end{table}

\paragraph{Limitations.}
\dataset uses one editing pipeline; while our artifact controls exclude trivial generator shortcuts, injected objectives may not capture the full nuance of real motives. Assigning one primary intent simplifies overlapping harms, and validation remains bounded by our taxonomy and reference-guided audits. Our benchmark evaluation protocol is zero-shot; we use fine-tuning only to probe transfer, leaving systematic evaluation of fine-tuned and retrieval-augmented detectors on \dataset for future work.

\section{Ethical Statement}
To mitigate dual-use risks, \dataset will be released only to verified researchers under a binding agreement, withholding reusable generation and editing prompts. Built from published news pairs under model terms of service, it adds no private personal data and marks all manipulations as synthetic. The taxonomy flags unsupported harmful reframing rather than adjudicating contested political views.

\section*{Acknowledgments}
This work was partially supported by National Natural Science Foundation of China (Nos. U25B2047, U23A20296, 72301284, 72601424).

{\small\bibliography{aaai2027}}


\end{document}